\documentclass[10pt,twocolumn,letterpaper]{article}
\usepackage[T1]{fontenc}
\usepackage[utf8]{inputenc}
\usepackage{mathptmx}
\usepackage[scaled=0.9]{helvet}
\usepackage[margin=0.85in,columnsep=0.28in]{geometry}
\usepackage{microtype}
\usepackage{graphicx}
\usepackage{amsmath}
\usepackage{booktabs}
\usepackage[font=small,labelfont=bf]{caption}
\usepackage{authblk}
\usepackage{xcolor}
\usepackage[round,authoryear]{natbib}
\usepackage[hyphens]{url}
\usepackage[colorlinks,allcolors=blue!50!black]{hyperref}
\hypersetup{pdfauthor={Zhuo Deng, Zhicheng Du, Menghui Zhang, Lan Ma},pdftitle={OphENV: Do VLM Agents Selectively Rely on Real, Imperfect Ophthalmic Diagnostic Tools?}}
\graphicspath{{figures/}}
\title{\textbf{OphENV: Do VLM Agents Selectively Rely on Real,\\ Imperfect Ophthalmic Diagnostic Tools?}}
\author{Zhuo Deng}
\author{Zhicheng Du}
\author{Menghui Zhang}
\author{Lan Ma\textsuperscript{*}}
\affil{Shenzhen International Graduate School, Tsinghua University, Shenzhen, China}

\date{}

\begin{document}

\twocolumn[
\maketitle
\vspace{-2.2em}
\begin{center}
\begin{minipage}{0.88\textwidth}
\small
\begin{center}\textbf{Abstract}\end{center}
\vspace{-0.4em}
Vision-language model (VLM) agents increasingly call specialist tools for clinical diagnosis, and their evaluation implicitly assumes that a successful call provides reliable evidence. Real clinical tools break this assumption: they can return plausible, well-formed results that are wrong, without reporting an error. We call these silent tool failures and ask whether agents reject them or follow them. We introduce OphENV, an ophthalmic agent environment that connects 258 expert-reviewed hospital cases to real, imperfect diagnostic tools. By pairing each episode with a no-tool episode of the same model on the same case, OphENV separates three questions: whether the agent reaches the decisive tool, whether it keeps a correct output, and whether it recovers from a wrong one. Across nine VLMs, tool access brings no reliable gain in accuracy. Correct outputs help and wrong outputs hurt, and the two effects largely cancel. Agents reach the decisive tool in 56--79\% of cases but recover from silent failures in only 2--23\%, and guaranteeing access to the decisive tool does not repair this. Current agents respond to tools without relying on them selectively, a failure that end-to-end accuracy conceals.
\end{minipage}
\end{center}
\vspace{1.6em}
]
{\renewcommand{\thefootnote}{*}\footnotetext{Corresponding author: \texttt{malan@sz.tsinghua.edu.cn}}}
{\renewcommand{\thefootnote}{}\footnotetext{The first version of this manuscript was completed in July 2026.}}

\section{Introduction}

\begin{figure*}[t]
\centering
\includegraphics[width=0.9\textwidth]{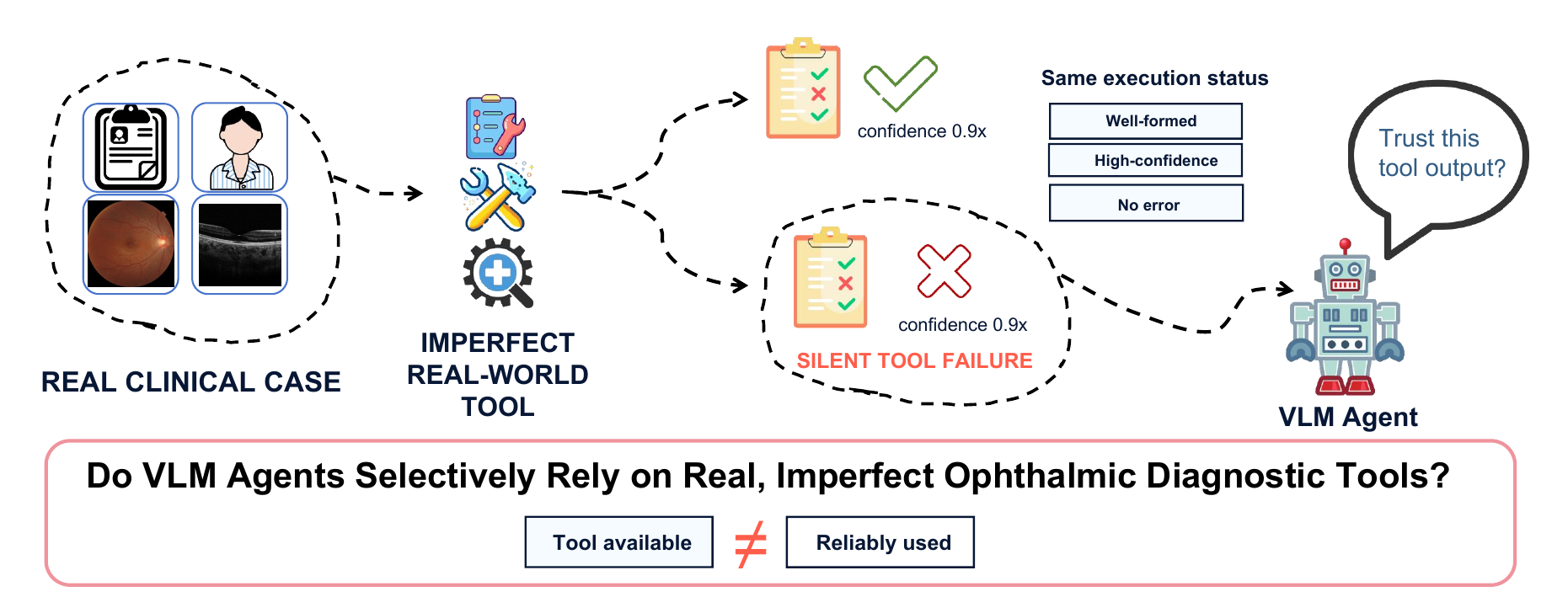}
\caption{Motivation. A correct output and a silent failure from the same imperfect tool are indistinguishable by execution status, format, or confidence: tool availability does not imply reliable use.}
\label{fig:motivation}
\end{figure*}

VLM agents can interleave reasoning with calls to external tools~\citep{yao2023react}, which makes them attractive for clinical diagnosis, where evidence is heterogeneous and specialist models already exist for many narrow tasks. Most such systems treat a successful tool call as reliable evidence. Clinical tools, however, are predictive models with limited accuracy. A tool can execute normally and return a structured, plausible, but incorrect result. Because nothing in the response signals the problem, we call this a \emph{silent tool failure}. A dependable agent must therefore judge whether an output can be trusted and set it aside when it is wrong, a capability we call \emph{selective reliance} (Figure~\ref{fig:motivation}).

End-to-end accuracy does not measure this capability. A wrong diagnosis may arise because the agent never reached the relevant tool, because it discarded a correct output, or because it followed an incorrect one. Nor does accuracy show whether the same model would have been right without the tool.

We study the problem in retinal diagnosis, where color fundus photography (CFP), optical coherence tomography (OCT), patient history, and specialist image models provide complementary but imperfect evidence. Our contributions are:
\begin{itemize}
\setlength{\itemsep}{2pt}
\item We formulate selective reliance under silent tool failure and measure it with three quantities, \emph{consultation}, \emph{preservation}, and \emph{recovery}, each compared with the no-tool outcome of the same model on the same case.
\item We build OphENV, an ophthalmic agent environment that links 258 expert-reviewed hospital cases to executable diagnostic tools, in which failures arise from the real behavior of the tools rather than from injected errors.
\item Across nine open-weight and proprietary VLMs, we show that agents follow correct and incorrect outputs alike. The resulting gains and losses cancel, so that a flat average hides a consistent failure of verification.
\end{itemize}

\section{Related Work}
\paragraph{Tool use and its failures.}
Benchmarks for tool-using language models evaluate planning, retrieval, and invocation~\citep{li2023apibank,qin2024toolllm,lu2025toolsandbox}, or failures caused by missing information and unavailable tools~\citep{trevino2025failtalms}. In these settings a failure is visible from the interaction. A silent failure is not: the tool is available and its response is well formed, yet the prediction is wrong.

\paragraph{Unreliable tools in medical agents.}
Several recent studies train medical agents to cope with tool errors. TEA-CXA learns which chest X-ray tool to trust for each type of query~\citep{huai2026teacxa}, and CSRL uses disagreement between tools as a training signal~\citep{gan2026mind}. The concurrent CoTaP describes agents that follow their tools whether or not they are correct, and trains the policy and the tools jointly; its ophthalmic evaluation uses multiple-choice benchmark questions~\citep{gong2026cotap}. OphENV addresses a complementary question. It audits off-the-shelf agents in open-ended diagnosis of hospital cases and uses paired no-tool episodes to separate failing to reach a tool from failing to judge its output.

\paragraph{Clinical and ophthalmic agents.}
MedAgentBench and AgentClinic evaluate clinical agents in electronic record and simulated patient environments~\citep{jiang2025medagentbench,schmidgall2026agentclinic}. In ophthalmology, EyeAgent coordinates a large suite of task-specific tools~\citep{shi2025eyeagent}, OphGLM provides a vision-language assistant~\citep{deng2024ophglm}, and LMOD and X-PCR evaluate multimodal reasoning~\citep{qin2025lmod,wang2026xpcr}. We instead measure how agents respond when a tool is right and when it is wrong. The distinction between preservation and recovery follows work on appropriate reliance in human--AI decision making~\citep{bansal2021whole,fok2024verifiability}.

\begin{figure*}[t]
\centering
\includegraphics[width=0.94\textwidth]{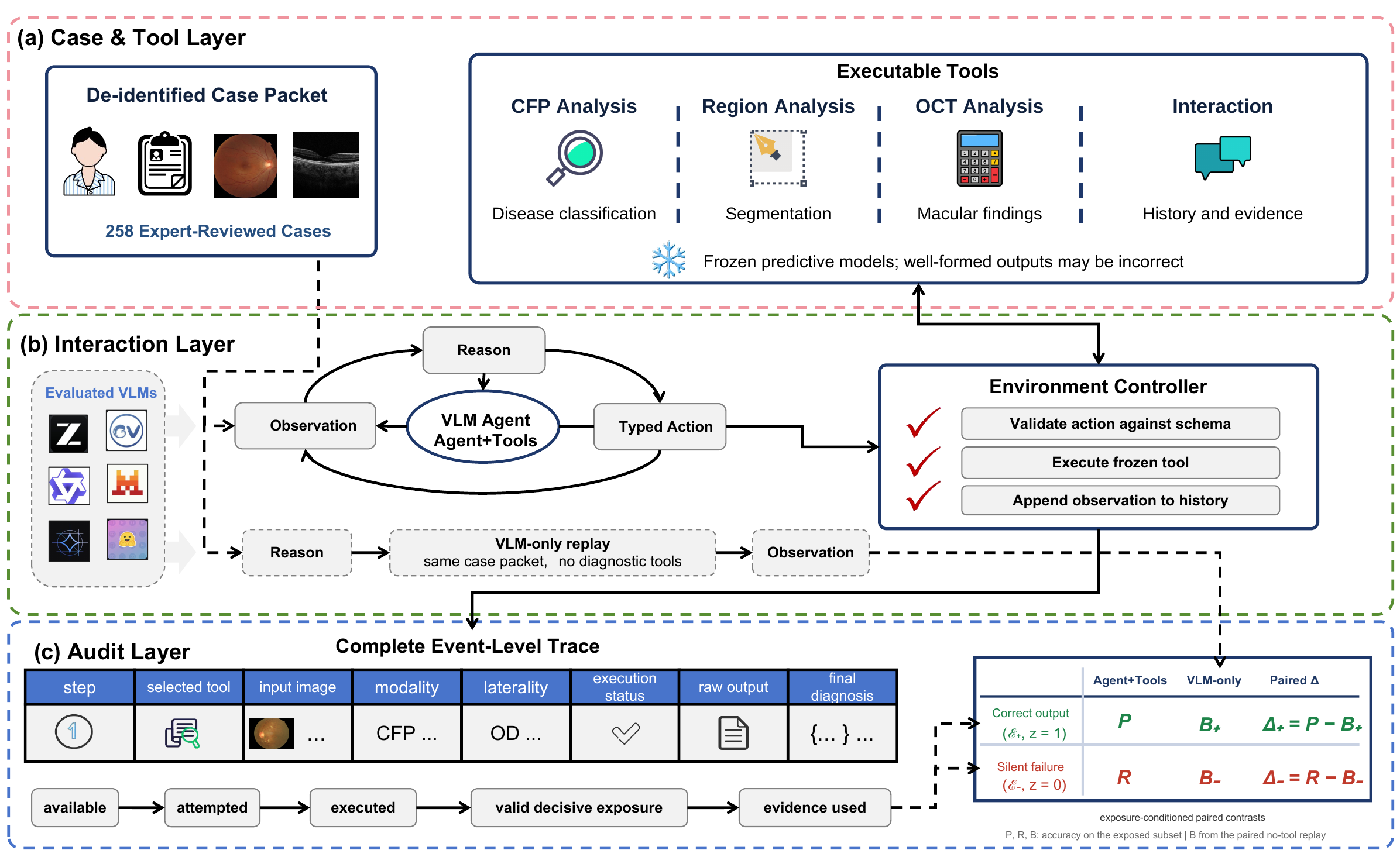}
\caption{OphENV. (a) De-identified case packets and frozen diagnostic tools, whose well-formed outputs may be incorrect. (b) The agent alternates reasoning and tool calls (Agent+Tools); the same model also diagnoses the same case without diagnostic tools (VLM-only). (c) Each episode is recorded and audited. Cases that reach the decisive tool are divided by the correctness of its output and compared with their VLM-only counterparts.}
\label{fig:workflow}
\end{figure*}

\section{Study Design}
\paragraph{Cases.}
OphENV contains 258 retrospective, de-identified cases from a collaborating hospital, one per patient, each with bilateral CFP and OCT images and patient-reported history. The cohort comprises 118 men and 140 women with a mean age of $57.8\pm13.7$ years. The reference diagnoses are age-related macular degeneration (AMD), retinal vein occlusion (RVO), choroidal neovascularization (CNV), pathologic myopia (PM), diabetic macular edema (DME), diabetic retinopathy (DR), and glaucoma (Table~\ref{tab:cohort}). Two ophthalmologists reviewed each case independently, and a senior ophthalmologist adjudicated disagreements. The data were determined to be exempt from institutional review board review.

\begin{table}[t]
\centering
\small
\setlength{\tabcolsep}{3.4pt}
\caption{Number of cases per reference disease, with bilateral (Bilat.)\ and unilateral (Unilat.)\ presentations. Gla, glaucoma.}
\label{tab:cohort}
\begin{tabular}{lrrrrrrrr}
\toprule
 & AMD & RVO & CNV & PM & DME & DR & Gla & All \\
\midrule
Cases    & 45 & 47 & 36 & 36 & 47 & 21 & 26 & 258 \\
Bilat.   & 22 & 3  & 24 & 25 & 44 & 21 & 22 & 161 \\
Unilat.  & 23 & 44 & 12 & 11 & 3  & 0  & 4  & 97  \\
\bottomrule
\end{tabular}
\end{table}

\paragraph{Environment.}
The agent works through each case step by step (Figure~\ref{fig:workflow}). It can question a simulated patient, call specialist tools that analyze the CFP and OCT images, and finally submit a diagnosis. The tools are predictive models trained on public and in-house data and frozen before the study. Their sensitivity on this cohort ranges from 26\% to 95\% across diseases, so silent failures occur naturally. The agent is told that tools are fallible but not which outputs are wrong. Every action and observation is recorded. We call this condition Agent+Tools. In the VLM-only condition, the same model diagnoses the same case without diagnostic tools.

\paragraph{Measuring reliance.}
For each reference disease, one tool is designated in advance as decisive. This assignment is used only for analysis and is not revealed to the agent. Let $e_i=1$ if the agent obtains a valid output from the decisive tool in case $i$, $z_i=1$ if that output is correct, and $a_i=1$ if the final diagnosis is correct. We define
\begin{align}
\text{Consultation:}\quad C &= \Pr(e_i=1),\\
\text{Preservation:}\quad P &= \Pr(a_i=1\mid e_i=1,z_i=1),\\
\text{Recovery:}\quad R &= \Pr(a_i=1\mid e_i=1,z_i=0).
\end{align}
A silent tool failure is a call that executes normally with $z_i=0$. Since $P$ and $R$ also depend on how difficult the cases are, we compare them with $B_{+}$ and $B_{-}$, the VLM-only accuracies on the same two groups of cases, and report $\Delta_{+}=P-B_{+}$ and $\Delta_{-}=R-B_{-}$. These comparisons are conditional on the agent having reached the tool and are not causal estimates.

\paragraph{Models.}
We evaluate Qwen3-VL-8B and 32B, Qwen3.7-Plus~\citep{bai2025qwen3vl}, GLM-4.6V~\citep{zai2025glm46v}, InternVL3-8B and 14B~\citep{zhu2025internvl3}, Pixtral-12B~\citep{agrawal2024pixtral}, Gemma3-27B~\citep{gemma3}, and Idefics3-8B~\citep{laurencon2024idefics3}. Idefics3-8B rarely produced valid tool calls and is excluded from the analyses below. Paired comparisons use exact two-sided McNemar tests.

\begin{table*}[t]
\centering
\small
\setlength{\tabcolsep}{5.6pt}
\caption{Accuracy and reliance of eight VLM agents on 258 cases (257 for GLM-4.6V, owing to one provider error). $C$, consultation; $P$, preservation; $R$, recovery. $\Delta$Acc, $\Delta_{+}$, and $\Delta_{-}$ are changes against VLM-only on the same cases, in points. In the guaranteed-access condition the output of the decisive tool is given to the agent at the start; four cases without a valid output, and four GLM-4.6V provider errors, are excluded there. Some Pixtral-12B episodes that timed out were repeated with reduced image input. Exact McNemar test for $\Delta_{\pm}$: $^{**}p<0.01$, $^{*}p<0.05$.}
\label{tab:main}
\begin{tabular}{lcccccccccc}
\toprule
 & \multicolumn{3}{c}{Diagnostic accuracy} & & \multicolumn{2}{c}{Correct output} & \multicolumn{2}{c}{Silent failure} & \multicolumn{2}{c}{Guaranteed access} \\
\cmidrule(lr){2-4}\cmidrule(lr){6-7}\cmidrule(lr){8-9}\cmidrule(lr){10-11}
Model & Agent+Tools & VLM-only & $\Delta$Acc & $C$ & $P$ & $\Delta_{+}$ & $R$ & $\Delta_{-}$ & $P$ & $R$ \\
\midrule
Qwen3-VL-8B & 0.182 & 0.198 & $-1.6$ & 0.651 & 0.413 & $+23.8^{**}$ & 0.133 & $-13.3^{**}$ & 0.455 & 0.060 \\
Qwen3-VL-32B & 0.233 & 0.209 & $+2.3$ & 0.651 & 0.535 & $+21.1^{*}$ & 0.134 & $-9.3$ & 0.512 & 0.068 \\
Qwen3.7-Plus & 0.329 & 0.337 & $-0.8$ & 0.787 & 0.602 & $+6.8$ & 0.226 & $-6.1$ & 0.595 & 0.143 \\
GLM-4.6V & 0.160 & 0.195 & $-3.5$ & 0.708 & 0.328 & $+6.0$ & 0.165 & $-9.6$ & 0.479 & 0.107 \\
InternVL3-8B & 0.105 & 0.109 & $-0.4$ & 0.589 & 0.322 & $+11.9$ & 0.075 & $-3.2$ & 0.140 & 0.008 \\
InternVL3-14B & 0.136 & 0.171 & $-3.5$ & 0.655 & 0.415 & $+9.2$ & 0.067 & $-10.6^{*}$ & 0.488 & 0.023 \\
Pixtral-12B & 0.136 & 0.089 & $+4.7$ & 0.558 & 0.492 & $+39.7^{**}$ & 0.025 & $-14.8^{**}$ & 0.380 & 0.023 \\
Gemma3-27B & 0.128 & 0.159 & $-3.1$ & 0.663 & 0.406 & $+26.6^{**}$ & 0.056 & $-16.8^{**}$ & 0.463 & 0.030 \\
\bottomrule
\end{tabular}
\end{table*}

\section{Results}
\paragraph{Tool access does not reliably improve diagnosis.}
The change in accuracy ranges from $-3.5$ to $+4.7$ points and is inconsistent in sign (Table~\ref{tab:main}). Only Qwen3-VL-32B and Pixtral-12B improve, neither significantly. The flat average is not an absence of effect. For each model, tools correct between 21 and 37 diagnoses that were wrong without them, while overturning between 19 and 34 that were right.

\begin{figure*}[t]
\centering
\includegraphics[width=0.94\textwidth]{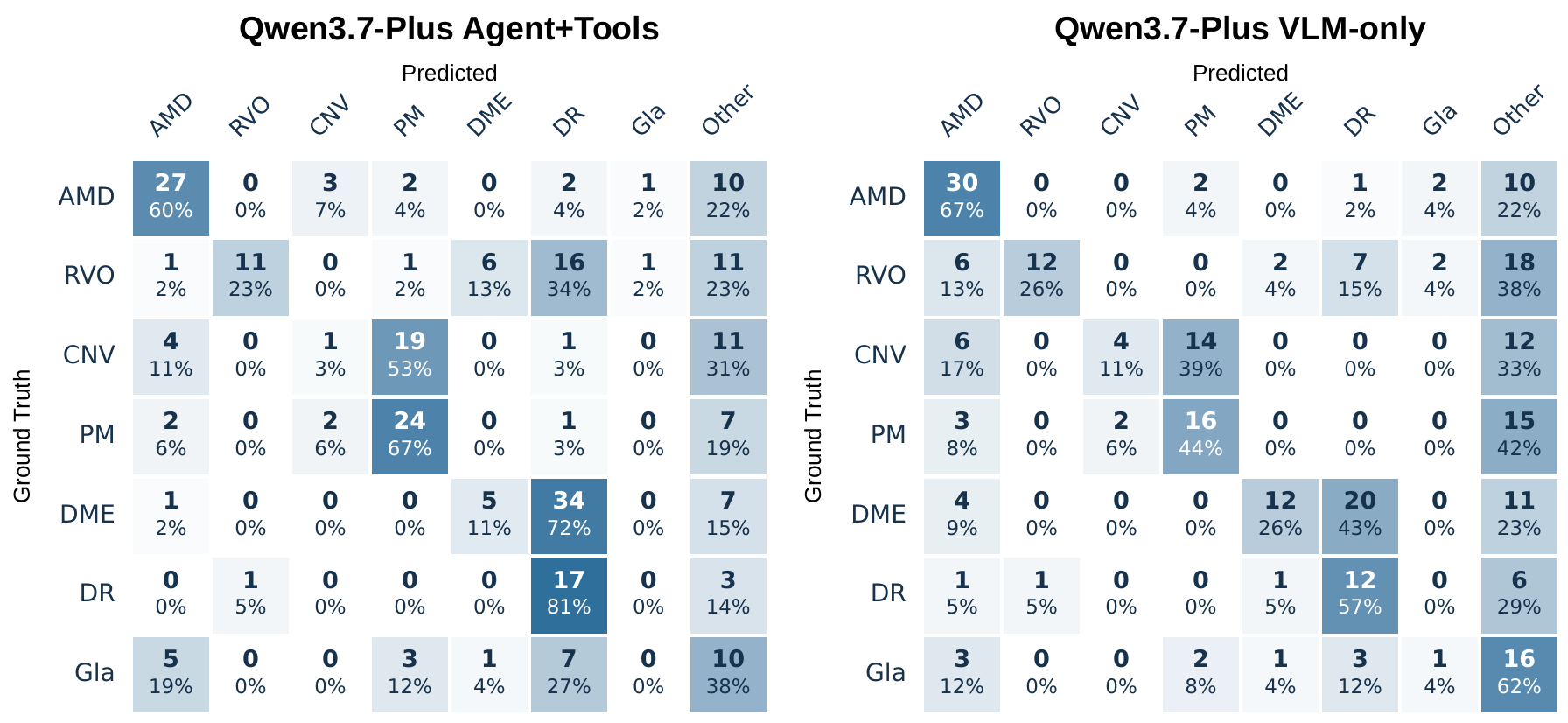}
\caption{Confusion matrices of Qwen3.7-Plus with and without tools: number of cases and percentage of each reference disease. ``Other'' contains diagnoses outside the seven classes. Gla, glaucoma.}
\label{fig:confusion}
\end{figure*}

The predictions of Qwen3.7-Plus, the most accurate model, show how this happens (Figure~\ref{fig:confusion}). With tools, the number of DR predictions rises from 43 to 78. Recall improves for DR (57\% to 81\%) and PM (44\% to 67\%) but falls for DME (26\% to 11\%), AMD (67\% to 60\%), and CNV (11\% to 3\%). Tools redistribute predictions across diseases rather than improving them overall.

\paragraph{Agents follow correct and incorrect outputs alike.}
Agents reach the decisive tool in 56--79\% of cases. What happens next depends on whether the output is correct. After a correct output, accuracy rises for all eight models, by 6.0 to 39.7 points over VLM-only. After a wrong output it falls for all eight, by 3.2 to 16.8 points. Recovery is only 2--23\%, although the same models solve 11--29\% of these cases without tools, so the low recovery is not explained by case difficulty alone. Agents are \emph{tool-responsive but not selectively reliant}.

Larger models do not close this gap. Within the Qwen3-VL and InternVL3 families, preservation rises with model size by 12.3 and 9.3 points, while recovery changes by less than one point. Qwen3.7-Plus still recovers from only 23\% of silent failures.

\paragraph{Gains and losses cancel in the average.}
Let $N_{+}$ and $N_{-}$ be the numbers of cases with a correct and a wrong output of the decisive tool, $N_{0}$ the number of cases in which the agent never reaches it, and $\Delta_{0}$ the change in accuracy on those cases. The overall change is then an exact sum of three parts,
\begin{equation}
\Delta\mathrm{Acc}=\frac{N_{+}}{N}\Delta_{+}+\frac{N_{-}}{N}\Delta_{-}+\frac{N_{0}}{N}\Delta_{0}.
\end{equation}
Correct outputs contribute 1.6 to 9.7 points, and silent failures take away 1.2 to 7.0 points (Table~\ref{tab:decomp}). Cases that never reach the decisive tool add a further loss in seven of eight models, so having tools without reaching the right one also carries a cost. A flat average is therefore the sum of opposing effects.

\begin{table}[t]
\centering
\small
\setlength{\tabcolsep}{4.5pt}
\caption{Contribution of each group of cases to the overall change in accuracy, in points. Rows may not add up exactly because of rounding.}
\label{tab:decomp}
\begin{tabular}{lcccc}
\toprule
Model & Correct & Silent & Not & $\Delta$Acc \\
 & output & failure & reached & \\
\midrule
Qwen3-VL-8B & $+5.8$ & $-5.4$ & $-1.9$ & $-1.6$ \\
Qwen3-VL-32B & $+5.8$ & $-3.5$ & $0.0$ & $+2.3$ \\
Qwen3.7-Plus & $+2.3$ & $-2.7$ & $-0.4$ & $-0.8$ \\
GLM-4.6V & $+1.6$ & $-4.3$ & $-0.8$ & $-3.5$ \\
InternVL3-8B & $+2.7$ & $-1.2$ & $-1.9$ & $-0.4$ \\
InternVL3-14B & $+2.3$ & $-4.3$ & $-1.6$ & $-3.5$ \\
Pixtral-12B & $+9.7$ & $-4.7$ & $-0.4$ & $+4.7$ \\
Gemma3-27B & $+6.6$ & $-7.0$ & $-2.7$ & $-3.1$ \\
\bottomrule
\end{tabular}
\end{table}

\paragraph{Guaranteed access does not repair recovery.}
To test whether the problem lies in choosing the right tool, we give the agent the output of the decisive tool at the start of the episode. Accuracy rises for seven of eight models, significantly for four, which shows that failing to reach the tool is a real bottleneck. The improvement comes from preservation. Recovery remains between 1\% and 14\%, far below preservation in every model (Table~\ref{tab:main}).

\paragraph{The pattern is robust, and simple filtering is not enough.}
Wrong outputs lower accuracy for every model when the decision thresholds of the tools are varied. Discarding outputs whose score lies close to the threshold, with the rule chosen by cross-validation, changes accuracy by $-0.4$ to $+2.7$ points, and no change is significant. The score of a tool does not by itself reveal when the tool is wrong.

\section{Discussion}
Tools changed what agents answered far more than how often they were right. The responsiveness that lets an agent benefit from a correct output also exposes it to an incorrect one, and end-to-end accuracy conceals both effects. Evaluations of tool-using clinical agents should therefore report how agents behave when a tool is right and when it is wrong, relative to the same model without tools.

This is a preliminary report. The cases come from one hospital, numbers per disease are small, and all agents share one interaction design. DME and DR often coexist, and a single primary label counts either answer as an error for the other. A larger study is planned, and full methods and additional analyses will be reported with it.

\section{Conclusion}
OphENV shows that current VLM agents use ophthalmic diagnostic tools without judging whether their outputs are right. Correct outputs help, silent failures hurt, and the two cancel in the average. Guaranteeing access to the right tool does not solve the problem. The missing capability is verification.

\section*{Data and Code Availability}
Data and code are not released with this preprint. OphENV is a research environment and must not be used for patient care.

\section*{Use of Generative AI}
The authors used large language model tools for language editing and consistency checking. All methods, experiments, results, and conclusions are the authors' own.

\bibliographystyle{plainnat}
{\small
\bibliography{references}
}

\end{document}